%% file: main.tex
\documentclass[letterpaper]{article} %
\usepackage{aaai2027}  %
\nocopyright
\usepackage[hyphens]{url}  %
\usepackage{graphicx} %
\usepackage{natbib}  %
\usepackage{caption} %
\usepackage{algorithm}
\usepackage{algorithmic}

\usepackage{newfloat}
\usepackage{listings}
\DeclareCaptionStyle{ruled}{labelfont=normalfont,labelsep=colon,strut=off} %
\floatstyle{ruled}
\newfloat{listing}{tb}{lst}{}
\floatname{listing}{Listing}

\usepackage{booktabs}

\usepackage{tcolorbox}
\tcbset{
  summarybox/.style={
    colback=white, colframe=black, boxrule=0.4pt, arc=0pt,
    left=3pt, right=3pt, top=1.5pt, bottom=1.5pt,
    boxsep=0pt,
    before skip=3pt, after skip=3pt,
    fontupper=\footnotesize\itshape\bfseries,
    halign=justify
  }
}
\title{Style or Signature? Emoji Fingerprints of AI Coding Agents in Pull Requests}
\author{
    Zainb Maged Zahran,
    Fatma Abu Al Wafa,
    Wafaa Mohamed Elsayed,
    Mostafa Mohamed Mostafa,
    Timofey Sanko,
    Yuan Tian
}
\affiliations{
    School of Computing, Queen's University, Kingston, ON, Canada\\
    25vpgv@queensu.ca, 25qgkp@queensu.ca, 25phxp@queensu.ca,
    25llky@queensu.ca, timofey.sanko@queensu.ca\corresponding, y.tian@queensu.ca
}

\begin{document}

\maketitle

\newif\ifcomments
\commentsfalse    %

\ifcomments
    \newcommand{\tim}[1]{\textcolor{blue}{\textit{[Tim: #1]}}}
    \newcommand{\yuan}[1]{\textcolor{red}{\textit{[Yuan: #1]}}}
    \newcommand{\fix}[1]{\textcolor{green!50!black}{\textit{[Fix: #1]}}}
\else
    \newcommand{\tim}[1]{}
    \newcommand{\yuan}[1]{}
    \newcommand{\fix}[1]{}
\fi
\begin{abstract}
\input{abstract}

\end{abstract}

\section{Introduction}\label{sec:intro}
\input{intro}

\section{ Related Work}\label{sec:background}
\input{background}

\section{Dataset and Study Design}\label{sec:data}
\input{data}

\section{Results}\label{sec:results}
\input{results}

\subsection{RQ1: Emoji Profiles (Type, Position, Density, Range)}\label{sec:rq1}
\input{rq1}

\subsection{RQ2: Are the Differences Meaningful and Robust?}\label{sec:rq2}
\input{rq2}

\subsection{RQ3: Can the Agent Be Identified from Emoji Features?}\label{sec:rq3}
\input{rq3}

\section{Discussion}\label{sec:discuss}
\input{discuss}

\section{Threats to Validity}\label{sec:threats}
\input{threats}

\section{Conclusion and Future Work}\label{sec:con}
\input{conclusion}

\nocite{*}
\bibliography{references}

\end{document}

%% file: abstract.tex
AI coding agents now open millions of pull requests (PRs) on GitHub, and their descriptions often contain emoji. If each agent uses emoji in its own way, emoji could act as a fingerprint that reveals which agent wrote a PR. However, many of these emoji come from templates: footers, title prefixes and other text that the tool or its configuration adds to many PRs, rather than text the agent writes for that PR. A fingerprint built on templates would reflect the tool's signature, not the agent's style. We examine this distinction on AIDev, a corpus of 7.69M PRs from six AI coding agents, using a strict detector of Unicode emoji and GitHub shortcodes (ASCII emoticons excluded) and a frequency-based filter that separates template text from composed text. Of all PRs, 41\% contain an emoji, but only 8.4\% still do once templates are removed: about four in five emoji-bearing PRs contain template emoji only. Title templates matter most for Google's Jules, whose titles often open with a fixed emoji persona prefix. The emoji that agents do compose still differ across agents in density, position and range, and on their own identify the agent well above chance in repositories unseen during training (macro-F1 0.62 vs. 0.17 for chance). The emoji fingerprint of AI coding agents is therefore mostly signature, but an agent-specific style remains. Studies that use PR text to describe or identify agents should remove templates first, since templates inflate the differences between agents.

%% file: intro.tex
AI coding agents now submit changes through the same pull-request (PR)
interface that human developers use \cite{li2025rise}, and their PR titles
and descriptions are written for the same reviewers. Emoji are a common
part of such developer text. For human developers, prior work has
characterized what emoji are used for, mainly expressing sentiment in
issues and PRs but also emphasizing content \cite{lu2018emoji}, with
intentions that vary within a conversation \cite{rong2022empirical}, and
has linked their use to participation and issue resolution
\cite{zhou2024emoji}. For coding agents, we know little: which emoji they
use, where they place them, and whether each agent has its own
characteristic pattern, an emoji fingerprint. This matters because an
agent's writing habits come largely from its model, system prompt and
tooling rather than from an individual author, so a fingerprint would
describe how a product, deployed across thousands of repositories,
presents its work to reviewers. It would also help recognize an agent's
contributions when its explicit signature is missing, since signatures
are optional and can be disabled or deleted \cite{claudecode_settings}.

Measuring such a fingerprint is not straightforward, because many emoji
in agent PRs are never composed for the PR. Agent tools, and users'
configurations of them, insert fixed text into the PRs they open, such as
footers and title prefixes, and repositories add their own PR templates.
We call such repeated text a \emph{template}. Emoji in templates form a
\emph{signature}; only emoji in the text the agent composes reflect its
\emph{style}. For example, Claude Code by default ends PR descriptions
with a robot emoji followed by ``Generated with Claude Code''
\cite{claudecode_settings}, whatever the change, and Jules PRs in
unrelated repositories carry the identical title ``Bolt: [performance
improvement]'' after a high-voltage emoji.\footnote{E.g.,
github.com/jgeofil/personal-web/pull/453 and
github.com/polancojoseph1/bridgebot/pull/345.} Such templates can dominate
emoji counts: in AIDev, the robot emoji occurs about 1.5M times, and
98.1\% of these occurrences are in template lines. Studies that count
emoji without separating templates therefore partly measure the
templates: a recent study of AIDev PR descriptions counts emoji per agent
and suggests that Claude Code uses emoji to enhance readability
\cite{watanabe2026communicate}, yet in our data 87.4\% of Claude Code's
emoji-bearing PRs carry only template emoji. A fingerprint built on
templates likewise identifies the signature instead of the style.
Existing work fingerprints agents from general PR features such as commit
messages, PR structure and code changes \cite{ghaleb2026fingerprinting};
it does not examine emoji, and its features do not separate template text
from composed text. Work on emotion in PRs, such as PRemo
\cite{coutinho2025premo}, studies messages written by humans.

In this paper, we study emoji in the titles and descriptions of agent-authored
PRs in AIDev \cite{li2025rise, li2026aidevdataset}, a dataset of 7.69M PRs from
six coding agents on GitHub. We separate template text from composed text and
ask how much of the apparent difference between agents remains once templates
are removed. After a preliminary audit of emoji prevalence and template
contamination, we address three research questions:

\textbf{RQ1 (Emoji profiles).} How do coding agents differ in the type (token category), position, density and range of their authored emoji?

\textbf{RQ2 (Significance and robustness).} Are these differences practically meaningful, and do they hold across repositories and under different template handling?

\textbf{RQ3 (Identifiability).} Can the authoring agent be identified from emoji features alone, and how much of that signal remains once templates are removed?

Our contributions are: (1) a strict emoji detector and a three-rule template filter (agent-, corpus- and repository-level frequency rules, applied to both PR bodies and titles); (2) a quantification of how much broad emoji matching and template text inflate emoji counts; (3) a six-agent comparison of authored-emoji profiles; and (4) a test of whether agents remain identifiable under random, repository-disjoint and time-disjoint splits, with and without templates.

%% file: background.tex
\noindent \textit{Emoji in developer communication.} \citet{lu2018emoji} gave a
first large-scale look at emoji on GitHub, finding sentiment to be the
main intention in issues and PRs; \citet{rong2022empirical} classified
the intentions behind emoji use in 2,712 open-source projects and found
that they vary within a conversation; and \citet{zhou2024emoji} linked
emoji use to developer participation and issue resolution. All three
study human authors.

\noindent \textit{Sentiment and emotion in software engineering.} Prior work has benchmarked sentiment tools for software-engineering text \cite{novielli2018benchmark}, used emoji as supervision for sentiment models \cite{chen2019sentimoji}, and built emotion labels for general text \cite{demszky2020goemotions} and PR discussions \cite{coutinho2025premo}. None of these covers agent-authored PRs, and we do not treat emoji as emotion labels.

\noindent\textit{Agent-authored contributions.} The AIDev dataset \cite{li2025rise, li2026aidev} documents PRs from AI coding agents, and \citet{ghaleb2026fingerprinting} fingerprint five agents (33,580 PRs) from 41 features covering commit messages, PR structure and code changes, reaching a 97.2\% weighted F1-score (about 0.89 macro-F1 from per-agent results) with five-fold cross-validation; their most discriminative features are multiline commit ratio, PR body length and bullet points. We differ in three ways. First, we study one feature family, emoji in PR titles and bodies, on a larger corpus (six agents; 645,499 authored-cohort PRs from 7.69M). Second, their features do not separate templates from composed text, so part of their signal may be signature; we test whether identification survives once templates (footers, repository PR templates and title prefixes) are removed. Third, we evaluate on unseen repositories and later time periods, whereas they use random stratified folds and list time-based validation as future work. \citet{watanabe2026communicate} compare PR description features, including emoji density, across agents but do not separate templates.

%% file: data.tex
Our pipeline has four stages. First, a legacy pattern matcher flags candidate PRs in AIDev, and the strict detector removes matches that are not emoji (Data Source; Strict Detection and Text Cleaning). Second, frequency rules at the agent, corpus and repository level identify template lines and title prefixes (Template Removal; Title Templates). Third, each PR is stored in three views that keep or remove templates, so every comparison uses the same PRs (Analysis Views). Finally, we compute per-PR emoji measures (Measures), compare them across agents (RQ1, RQ2), and train classifiers to identify the agent (RQ3; Agent Identification).

\paragraph{Data Source.}
We use the AIDev v5 \texttt{all\_pull\_request} file (collection cutoff 31 March 2026), which has 7,685,281 PR rows from six agents \cite{li2026aidev}. A pattern-based detector from an earlier version of our pipeline (the legacy detector), which counts Unicode emoji, shortcodes, ASCII emoticons and kaomoji, flags 3,234,970 PRs (42.09\%). We run strict detection and template removal on all of them. As a check on the legacy flag, we also ran the strict detector on a deterministic sample of the other 4,450,311 PRs (those with $\left((\mathit{id}\cdot 2654435761) \bmod 2^{32}\right)/2^{32} < 0.01$; 44,621 PRs, 1.003\%). We analyze only PR titles and bodies; review comments, issues and commits are out of scope.

\paragraph{Strict Detection and Text Cleaning.}
Counting emoji, shortcodes, ASCII emoticons and kaomoji together inflates counts: strings such as \texttt{localhost:3000}, XPath and Windows paths like \texttt{D:\textbackslash} match the emoticon patterns, and short parenthesized strings with an arrow match the kaomoji pattern. The strict detector counts only (a) Unicode emoji that are fully or minimally qualified in the Unicode emoji data (default emoji presentation or an explicit VS16 selector) as defined in Unicode Technical Standard \#51 \cite{unicode2025uts51} (Emoji 18.0 data, \texttt{emoji-test.txt}), read through the Python \texttt{emoji} package, version 2.16.0, and (b) valid shortcode tokens. A shortcode is valid if its name is an alias of a qualified emoji in the same package and it is not directly preceded or followed by a colon or a word character, which rejects matches such as \texttt{std::vector} and \texttt{10:30:45}. ASCII emoticons and kaomoji are not counted. Before detection we remove HTML comments, fenced and inline code, and URLs, and process title and body as separate line sets. The same detector produces every measure below.

\paragraph{Template Removal.}
We operationalize a template as text that recurs verbatim, after normalization, in far more PRs than hand-written text would, because it is written once (by the tool, the user’s configuration or the repository) rather than for each PR. A body line is normalized by removing leading list, heading, quote and checkbox markers, replacing every run of digits with \texttt{0} and collapsing whitespace; case is preserved. Because URLs are removed beforehand, footers that differ only in a link or a number map to the same key. Body lines longer than 400 characters are never treated as templates.
A normalized emoji-bearing body line is a template if it satisfies any of three rules: it occurs in at least 15\% of an agent's strict-positive PRs; it occurs in at least 200 PRs overall; or it occurs in at least 50\% of the strict-positive PRs of a repository with at least 20 such PRs (a repository PR template). These thresholds are heuristic rather than tuned; we inspected the flagged lines (lists in the supplementary material). The corpus-level rule is an absolute count on purpose, since it targets lines repeated across many PRs whichever agent wrote them; it is reached more easily by high-volume agents (200 PRs is 0.01\% of Copilot's strict-positive PRs but 2.3\% of Cursor's), so large agents may lose more repeated lines. We do not extend the title-prefix rule to body lines, as it would also remove authored list items that begin with a common emoji. Line frequencies are collected in a streaming pass with lossy counting \cite{manku2002approximate}; the error is at most $2\times10^{-5}$ of an agent’s PRs (at most 63 PRs summed across agents for the 200-PR rule), and repository-level counts are exact. The rules identify 5 agent-level lines, 708 corpus-level lines and 563 (repository, line) pairs in 154 repositories. 

\paragraph{Title Templates.}
A fixed emoji prefix in the title is a template in the same sense as a footer. Each cleaned title yields up to two keys: its decorated prefix (the text before the first colon or spaced dash within 40 characters, if it carries an emoji, or the first two tokens when the title starts with an emoji) and its normalized full title (lowercased, digits replaced, truncated to 400 characters). The 40-character limit is a heuristic: prefixes such as \texttt{persona: task} are short labels, and the cap avoids splitting a sentence-like title at a distant colon. A key is a template under the same three rules as body lines, with counts over PRs that have a strict token in the title. The rules flag 3 agent-level, 27 corpus-level and 435 repository-level title keys.

\paragraph{Analysis Views.}
For every PR we store three views, with words, positions and densities recomputed on the remaining text: \textbf{T (strict)}, false positives removed and all templates kept; \textbf{B (body-filtered)}, body and repository templates removed and titles kept; and \textbf{A (authored)}, body, repository and title templates removed. The authored cohort is the 645,499 PRs with at least one emoji in view A. All view comparisons use these same PRs, so the differences between views in Table \ref{fig:monthly} reflect template removal alone.

\paragraph{Measures.}
For PR $i$ with $E_i$ detected tokens and $W_i$ words of cleaned text, emoji density is
\begin{equation}
    D_i = 100 \cdot \frac{E_i}{\max(W_i, 1)}.
    \label{eq:density}
\end{equation}
A word is a maximal run of Unicode word characters (letters, digits, underscore), so \texttt{snake\_case} is one word; emoji, punctuation and markup are not words. Words are counted after cleaning and, in views B and A, after template removal. We also record the token count $E_i$ and unique-token count; unique-emoji density (unique tokens per 100 words); emoji diversity (unique tokens divided by total tokens); the mean relative position of tokens (0 = start, 1 = end; a token's character offset divided by the text's character length, with the title first and then the body lines, counting only text kept in the view); the first-half fraction (tokens with relative position below 0.5); title and body presence flags; and a dominant category. Categories come from keyword rules: each emoji's lowercased English name in the \texttt{emoji} package is checked for substring matches against nine keyword lists, in the order face\_emotion, hand\_gesture, heart\_love, person\_body, animal\_nature, object\_tool, symbol\_check, food\_drink, activity; the first match is assigned and emoji matching none are \emph{other}. A PR's dominant category is its most frequent category, with ties going to the category that appears first in the text. Unique-category density and category diversity are defined analogously. The taxonomy is descriptive, not a validated emotion labelling. Per agent, Shannon entropy $H_S = -\sum_j p_j \log_2 p_j$ over the token distribution measures vocabulary concentration; normalized entropy $H_S/\log_2 V$ ($V$ = vocabulary size) ranges from 0 (one token) to 1 (all tokens equally frequent).

\paragraph{Statistical Analysis.}
Because the measures are skewed, we use Kruskal--Wallis tests \cite{kruskal1952use} across agents and report the effect size $\varepsilon^2 = H/(n-1)$ \cite{tomczak2014need} next to every $H$, read as negligible ($<0.01$), small ($0.01$--$0.06$), medium ($0.06$--$0.14$) or large ($\geq 0.14$) \cite{cohen1988statistical}. Since $H$ and $\chi^2$ grow with sample size, we never compare them across samples of different size. Pairwise comparisons use Mann--Whitney tests \cite{mann1947test} with Benjamini--Hochberg-adjusted $p$-values \cite{benjamini1995controlling} and Cliff's $\delta$ \cite{cliff1993dominance} as effect size (negligible $|\delta| < 0.147$, small $< 0.33$, medium $< 0.474$, otherwise large \cite{romano2006exploring}). $\chi^2$ tests report Cram\'er's $V$ \cite{cramer1946mathematical} and standardized residuals; $V$ is read against $0.10/\sqrt{df^*}$, $0.30/\sqrt{df^*}$ and $0.50/\sqrt{df^*}$ for small, medium and large \cite{cohen1988statistical}, with $df^*=\min(r-1,c-1)$: $df^*=1$ for title presence and $df^*=5$ for the six-agent by dominant-category table.

\paragraph{Agent Identification.}
We train logistic regression and random forest classifiers on three feature groups: eight PR-level aggregates (emoji diversity, category diversity, density and unique-emoji density per 100 words, mean relative position, first-half fraction, a title-presence flag and the token count), the dummy-coded dominant category, and counts of the 20 most frequent strict tokens in the corpus (the same 20 in both feature sets). Logistic regression uses standardized features, $L_2$ regularization with $C=1$, balanced class weights and at most 1,000 iterations. The random forest has 200 trees, balanced-subsample class weights and a minimum leaf size of 2; other parameters are scikit-learn defaults (unlimited depth, $\sqrt{p}$ features per split, Gini impurity). The sample is capped at 33,333 PRs per agent (200,000 divided by six), drawn uniformly without replacement from the agent's authored-cohort PRs; Devin and Cursor contribute all of their 16,161 and 4,749 PRs (154,242 in total), so macro-F1 is not comparable with performance on the natural class distribution. We evaluate four 75/25 protocols: stratified by agent; grouped by repository; a global time cutoff at the 75th percentile of creation time; and a per-agent time cutoff at each agent's own 75th percentile. Because agents active in a narrow window (e.g., Jules, Dec 2025–Jan 2026) can fall mostly on one side of the global cutoff, we report the share of each agent’s PRs after the cutoff. Each protocol is repeated with five seeds, which change the split and the model in the random and repository-disjoint protocols and only the model in the time-disjoint ones; we report mean $\pm$ s.d., with per-class F1 and importances from the seed-42 run. A stratified dummy classifier gives the chance reference. Features are built twice on the same PRs: from the strict view T (templates kept) and the authored view A (templates removed).

%% file: results.tex
The strict detector retains 3,149,420 of the 3,234,970 legacy-positive PRs (40.98\% of the 7,685,281-PR corpus), and 645,499 (8.40\%) keep at least one emoji after template removal. In the legacy-negative sample (44,621 of 4,450,311 PRs), no PR contained a strict token. By the rule of three \cite{hanley1983nothing}, the one-sided 95\% upper bound on the share of such PRs that contain a strict token is 3/44,621 = 0.0067\% (about 300 PRs, under 0.005\% of the corpus), assuming the sample is representative. Because the sample is dominated by OpenAI Codex (37,328 PRs), per-agent bounds are wider, from 0.008\% for Codex to 0.55\% for Devin (n = 548). Of the strict-positive PRs, 79.5\% have no emoji outside template lines, and 44.5\% of the 8,149,296 strict token occurrences are template-borne. The strict vocabulary has 1,714 distinct tokens; the legacy detector counted 340,139 distinct emoji-like outputs because ASCII emoticons and kaomoji inflated it. False positives and template contamination differ sharply across agents: ASCII or kaomoji matches alone account for 52.7\% of Codex's legacy-positive PRs, 23.5\% of Devin's and 20.4\% of Cursor's. Template-only PRs make up 87.4\% of Claude Code's and 75.8\% of Copilot's strict-positive PRs, against 6.0\% for Devin. Jules has 44.8\% template-only PRs once title prefixes are counted as templates.
The drop from legacy to strict has a second source besides ASCII and kaomoji matches: PRs the legacy detector flagged only because of text-presentation symbols (a bare warning sign, a copyright or trademark sign, an arrow without an emoji selector), which strict detector excludes. These are 5,511 Codex PRs (4.7\% of its legacy-positive PRs), 301 for Devin (1.3\%) and 243 for Cursor (2.1\%), and together with ASCII and kaomoji matches they account for the drop within 0.5 percentage points for every agent (Codex: 52.7\% + 4.7\% against a 57.3\% drop).

\begin{table}[!t]
\centering
\caption{Agent-level PR counts after strict detection and template removal. Template-only is relative to strict-positive PRs. ASCII/kaomoji-only and symbol-only (PRs whose only matches are text-presentation symbols that the strict detector excludes) are relative to legacy-positive PRs.}
\label{tab:agent-cohort}
\scriptsize
\setlength{\tabcolsep}{3pt}
\resizebox{\columnwidth}{!}{%
\begin{tabular}{lrrrrrr}
\toprule
\textbf{Agent} & \textbf{Legacy} & \textbf{Strict} & \textbf{Authored} & \textbf{Tmpl.-only (\%)} & \textbf{ASCII/kaomoji (\%)} & \textbf{Symbol-only (\%)}\\
\midrule
Copilot      & 1{,}528{,}026 & 1{,}524{,}417 & 369{,}025 & 75.8 & 0.2  & $<$0.1\\
Claude Code  & 1{,}490{,}344 & 1{,}485{,}656 & 186{,}906 & 87.4 & 0.3  & $<$0.1\\
OpenAI Codex & 116{,}556   & 49{,}734    & 33{,}597  & 32.4 & 52.7 & 4.7\\
Google Jules & 65{,}755    & 63{,}543    & 35{,}061  & 44.8 & 3.3  & 0.1\\
Devin        & 22{,}773    & 17{,}198    & 16{,}161  & 6.0  & 23.5 & 1.3\\
Cursor       & 11{,}516    & 8{,}872     & 4{,}749   & 46.5 & 20.4 & 2.1\\
\midrule
\textbf{All} & \textbf{3{,}234{,}970} & \textbf{3{,}149{,}420} & \textbf{645{,}499} & \textbf{79.5} & \textbf{2.4} & \textbf{0.2}\\
\bottomrule
\end{tabular}%
}
\end{table}

\begin{figure}[t]
    \centering
    \includegraphics[width=0.8\linewidth]{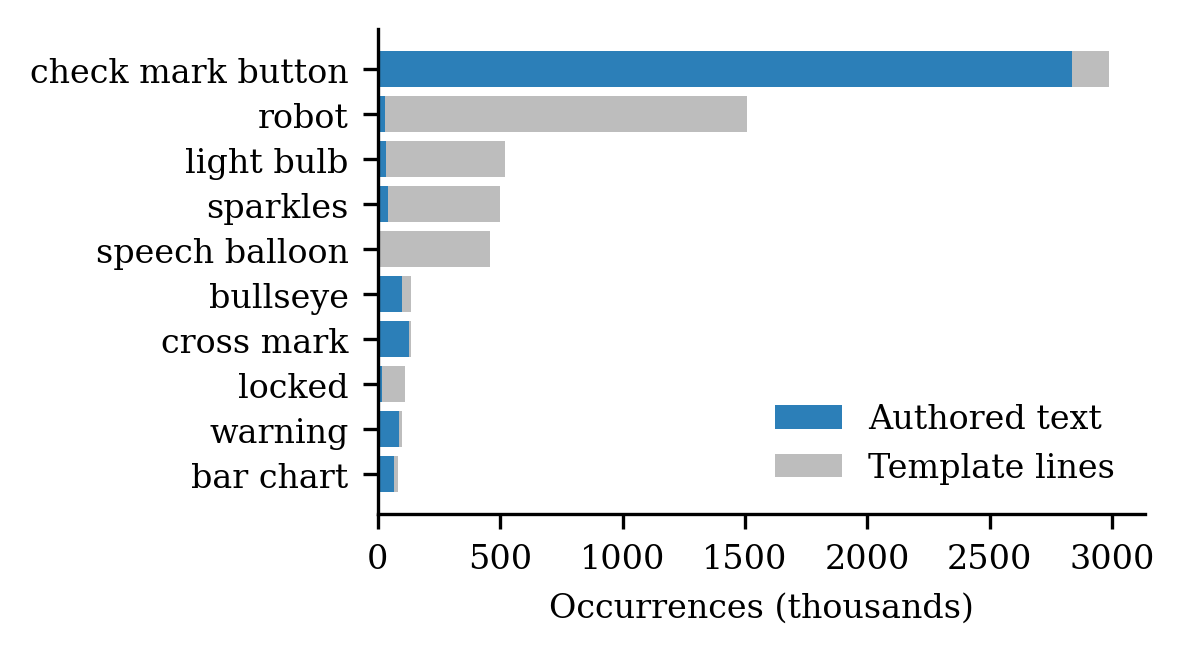}
    \caption{Ten most frequent strict emoji tokens, split into authored occurrences and occurrences inside template lines.} 
    \label{fig:top-tokens}
\end{figure}

The check mark (``check mark button'' in Figure~\ref{fig:top-tokens}) is the most frequent strict token (2{,}985{,}954 occurrences) and is almost entirely authored (95.0\%), consistent with its use as a status or checklist marker. The robot (98.1\% in templates) comes mainly from the Claude Code footer described in the Introduction. The speech balloon, light bulb and sparkles (98.9\%, 93.9\% and 91.7\% in templates) come mainly from Copilot’s standard PR footers, so these four tokens mostly measure two agents’ footers.

%% file: rq1.tex
\begin{tcolorbox}[summarybox]
\textit{\textbf{Agents differ most in how many distinct emoji and categories they use (unique-category density $\varepsilon^2$ = 0.24, unique-emoji density 0.19) and, less strongly, in density (0.13) and position (0.10). A check mark is about half or more of authored emoji for five of six agents, and Jules is the most distinctive agent on most measures.}}
\end{tcolorbox}
The authored cohort has 645,499 PRs from 164,027 repositories (Table~\ref{tab:authored-cohort}). As each PR has at least one authored token, statistics describe how agents use emoji when they use them, not how often; Copilot (57.2\%) and Claude Code (29.0\%) dominate pooled figures.

\begin{table}[tb]
\centering
\caption{Authored cohort by agent: PRs, repositories, tokens, and per-PR medians of token count ($n$), density ($D$, per 100 words) and mean relative position.}
\label{tab:authored-cohort}
\scriptsize
\setlength{\tabcolsep}{3pt}
\resizebox{\columnwidth}{!}{%
\begin{tabular}{lrrrrrr}
\toprule
\textbf{Agent} & \textbf{PRs} & \textbf{Repos} & \textbf{Tokens} & \textbf{Med. $n$} & \textbf{Med. $D$} & \textbf{Med. pos.} \\
\midrule
Copilot      & 369,025 & 106,146 & 2,905,832 & 5 & 1.34 & 0.54 \\
Claude Code  & 186,906 & 40,572  & 1,346,560 & 5 & 2.43 & 0.56 \\
OpenAI Codex & 33,597  & 12,214  & 81,752    & 1 & 1.83 & 0.77 \\
Google Jules & 35,061  & 3,093   & 105,911   & 3 & 3.25 & 0.26 \\
Devin        & 16,161  & 3,824   & 55,961    & 2 & 0.53 & 0.47 \\
Cursor       & 4,749   & 1,790   & 30,545    & 3 & 1.28 & 0.46 \\
\bottomrule
\end{tabular}%
}
\end{table}

\textbf{Density.} Median authored density ranges from 0.53 tokens per 100 words (Devin) to 3.25 (Jules), with the other agents between (Table~\ref{tab:authored-cohort}). Jules and Claude Code differ by 0.82 in median density, yet the effect is negligible ($|\delta|$ = 0.109), so median gaps can overstate contrasts. Against Copilot, our reference as the largest agent, the effect is large for Jules ($|\delta|$ = 0.487), medium for Claude Code (0.392) and Devin (0.349), small for Codex (0.265) and negligible for Cursor (0.032). Cliff's $\delta$ for all 15 agent pairs and every variable is in the supplementary material.

\begin{figure}[tb]
    \centering
    \includegraphics[width=0.88\linewidth]{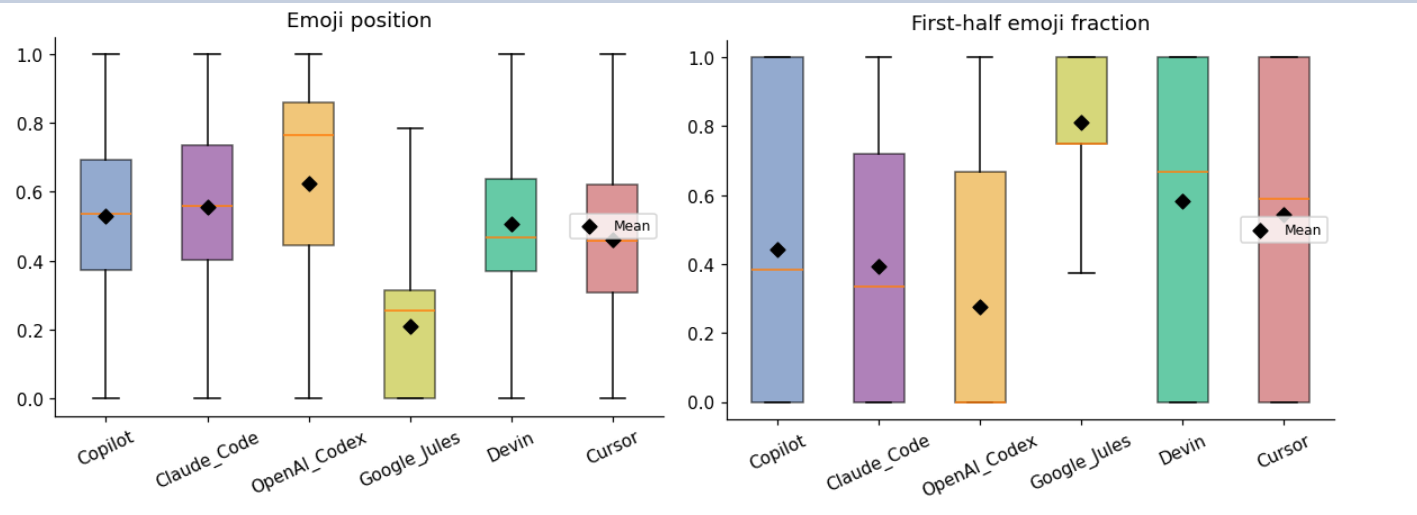}
    \caption{Distributions of emoji position (left) and first-half fraction (right) per PR, by agent. Boxes span the interquartile range, orange lines mark medians, and diamonds mark means.}
    \label{fig:position}
\end{figure}

\textbf{Position.} Title presence differs by agent ($\chi^2 = 35{,}433.6$, Cram\'er's $V = 0.234$, $df^*=1$, small). Jules places an emoji in the title of 22.4\% of its authored PRs and Codex of 14.8\%, against 1.5\% (Devin) to 7.1\% (Claude Code) for the other four agents. Jules has the lowest median relative position (0.26; first-half fraction 0.75; Figure~\ref{fig:position}) and Codex the highest (0.77).

Of the 62,550 Jules PRs with an emoji left in view B, 97.2\% had one in the title, usually in a persona prefix: a persona label (Bolt, Palette or Sentinel, marked by a high-voltage, palette or shield emoji) and a colon. These prefixes alone cover 75.7\% of Jules’ strict-positive PRs. Treating them as templates leaves 44\% of these PRs with no authored emoji; in the 35,061 that remain, the title-emoji rate falls from 95.1\% to 22.4\%.

\begin{figure}[tb]
    \centering
    \includegraphics[width=0.7\linewidth]{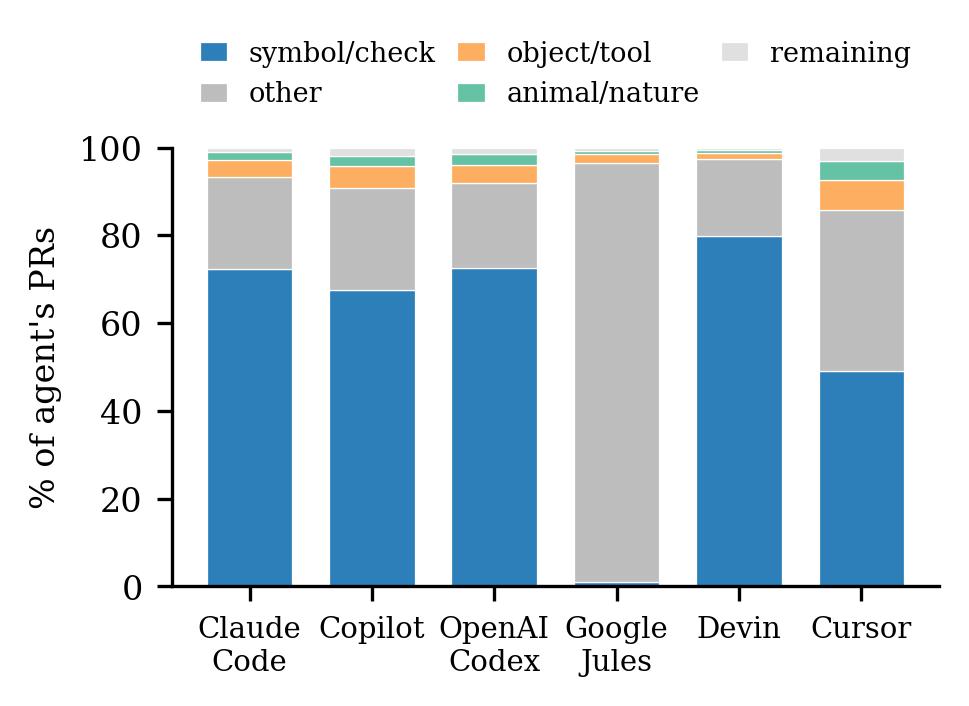}
    \caption{Dominant heuristic-category composition across six agents after body and title template removal.}
    \label{fig:category}
\end{figure}

\textbf{Type (category).} Dominant categories differ ($\chi^2 = 96{,}972.3$, Cram\'er's $V = 0.173$, $df^*=5$, medium; Figure~\ref{fig:category}), almost entirely because of Jules ($V \approx 0.04$ without it; $df^*=4$, negligible). The \emph{symbol\_check} leads for Devin (79.8\%), Codex (72.5\%), Claude Code (72.3\%) and Copilot (67.6\%) and is a plurality for Cursor (49.2\%). The check mark alone is about half to 70\% of authored occurrences for five agents (highest for Claude Code, 69.9\%) but 4.3\% for Jules. For Jules, 95.5\% of PRs fall in \emph{other} and 1.0\% in \emph{symbol\_check} (standardized residuals +253.6 and -149.6), mostly because its most frequent authored tokens (bullseye, light bulb, bar chart, high voltage) match none of the keyword lists. The \emph{face\_emotion} and \emph{heart\_love} categories stay below 0.5\% for every agent and hand gestures reach 1.5\% only for Cursor, so emotion-like emoji are rare in authored agent text.

\begin{table}[tb]
\centering
\caption{Range measures by agent: vocabulary (raw and rarefied to $N = 30{,}545$ occurrences), Shannon entropy $H_{\mathrm{S}}$ (bits; raw and normalized) and median per-PR unique-emoji ($U_e$) and unique-category ($U_c$) density.}
\label{tab:emoji-range}
\scriptsize
\setlength{\tabcolsep}{3pt}
\resizebox{\columnwidth}{!}{%
\begin{tabular}{lrrrrrr}
\toprule
\textbf{Agent} & \textbf{Vocab.} & \textbf{Voc.\ at $N$} & \textbf{$H_{\mathrm{S}}$} & \textbf{Norm.} & \textbf{Med.\ $U_e$} & \textbf{Med.\ $U_c$} \\
\midrule
Copilot      & 1,681 & 622 & 3.56 & 0.332 & 0.45 & 0.36 \\
Claude Code  & 1,260 & 437 & 2.78 & 0.269 & 0.81 & 0.66 \\
OpenAI Codex & 743   & 546 & 3.45 & 0.362 & 1.33 & 1.16 \\
Google Jules & 364   & 263 & 4.03 & 0.474 & 3.19 & 1.19 \\
Devin        & 422   & 350 & 3.06 & 0.351 & 0.37 & 0.33 \\
Cursor       & 480   & 480 & 4.17 & 0.468 & 0.73 & 0.56 \\
\bottomrule
\end{tabular}%
}
\end{table}

\textbf{Range.} All four per-PR range variables differ across agents (all BH-adjusted $p < 0.001$; Table~\ref{tab:repository-level}), with large effects for unique-category density ($\varepsilon^2 = 0.242$) and unique-emoji density (0.192), a medium effect for emoji diversity (0.105) and a small one for category diversity (0.0595). Per PR, Devin and Copilot are narrowest and Jules and Codex widest (median unique-emoji density 0.37, 0.45, 3.19 and 1.33; Table~\ref{tab:emoji-range}). Emoji diversity has a median of 1.0 for four agents but 0.40 for Claude Code and 0.43 for Copilot, whose PRs repeat tokens more often. This is partly mechanical (Codex has a median of one token per PR, and any single-token PR has diversity 1): among the 530,153 PRs with at least two tokens, only Jules keeps a median of 1.0; Codex, Devin and Cursor fall to 0.50 and Claude Code and Copilot to 0.33, and the effect remains medium ($\varepsilon^2 = 0.095$). Entropy is lowest for Claude Code (2.78 bits), where the check mark dominates, and highest for Jules (4.03) and Cursor (4.17). Raw vocabulary size mostly tracks volume, so we also rarefy every agent to 30,545 occurrences (Cursor's, the smallest), sampling without replacement 200 times. Vocabulary then ranges from 263 (Jules; 95\% interval 251--274) to 622 (Copilot; 598--646), and entropy from 2.75 bits (Claude Code; 2.72--2.80) to 4.17 (Cursor). The entropy ranking is unchanged, but Claude Code's vocabulary rank falls from second to fourth, below Codex and Cursor, so the raw ordering partly reflects volume.

%% file: rq2.tex
\begin{tcolorbox}[summarybox]
\textit{\textbf{The differences are statistically significant for every measure, and seven of nine show medium or large effects ($\varepsilon^2$ 0.06--0.24); unique-token count and category diversity are small. Density and position effects are largely unchanged at repository level, while emoji diversity and range weaken by a fifth to a third. All differences remain confounded with time window and residual templates, and we make no causal claims about agent effects.
}}
\end{tcolorbox}
Kruskal--Wallis tests are significant for all nine continuous variables (BH-adjusted $p < 0.001$), as are the category and title-presence $\chi^2$ tests. Since significance is uninformative at 645,499 PRs, we judge effect size (Table 4); seven of nine are medium or large, and only unique-token count (0.033) and category diversity (0.0595) are small. 

\textbf{Repository level.} Repository-level tests use per-repository, per-agent medians (167,639 units from 164,027 repositories). $H$ shrinks by 68--83\%, but $n$ shrinks by 74\% (645,499 to 167,639), so $H$ is not comparable across levels. On $\varepsilon^2$, which does not grow with sample size, density and position change by less than 10\% (density 0.125 to 0.112), emoji diversity and the two unique densities fall by 19–34\%, and the other four measures rise by 14–22\% (Table 4). Single-PR units are included (59.6\% of units); restricting to the 67,743 units with at least two PRs raises every effect size (density $\varepsilon^2$ from 0.112 to 0.195), so the check is conservative. Repository composition thus explains part of the diversity and range signal but little of the density and position signal; the check does not replace clustered or mixed-effects inference.

\begin{table}[ht]
\centering
\caption{Kruskal--Wallis statistics and $\varepsilon^2$ effect sizes for all nine continuous variables at PR and repository levels. Repository-level observations are per-repository, per-agent medians.}
\label{tab:repository-level}
\scriptsize
\setlength{\tabcolsep}{4pt}
\resizebox{\columnwidth}{!}{%
\begin{tabular}{lrrrr}
\toprule
\textbf{Variable} & \textbf{PR-level $H$} & \textbf{PR-level $\varepsilon^2$} & \textbf{Repo-level $H$} & \textbf{Repo-level $\varepsilon^2$} \\
\midrule
Emoji density            & 80,363  & 0.125 & 18,831 & 0.112 \\
Emoji diversity          & 67,815  & 0.105 & 11,549 & 0.069 \\
Unique-emoji density     & 124,026 & 0.192 & 24,951 & 0.149 \\
Mean relative position   & 66,159  & 0.103 & 16,556 & 0.099 \\
First-half fraction      & 39,329  & 0.061 & 12,334 & 0.074 \\
Token count              & 57,816  & 0.090 & 18,304 & 0.109 \\
Unique-token count       & 21,120  & 0.033 & 6,247  & 0.037 \\
Unique-category density  & 156,040 & 0.242 & 32,887 & 0.196 \\
Category diversity       & 38,408  & 0.0595 & 11,456 & 0.068 \\
\bottomrule
\end{tabular}%
}
\end{table}

\begin{figure}[ht]
    \centering
    \includegraphics[width=0.7\linewidth]{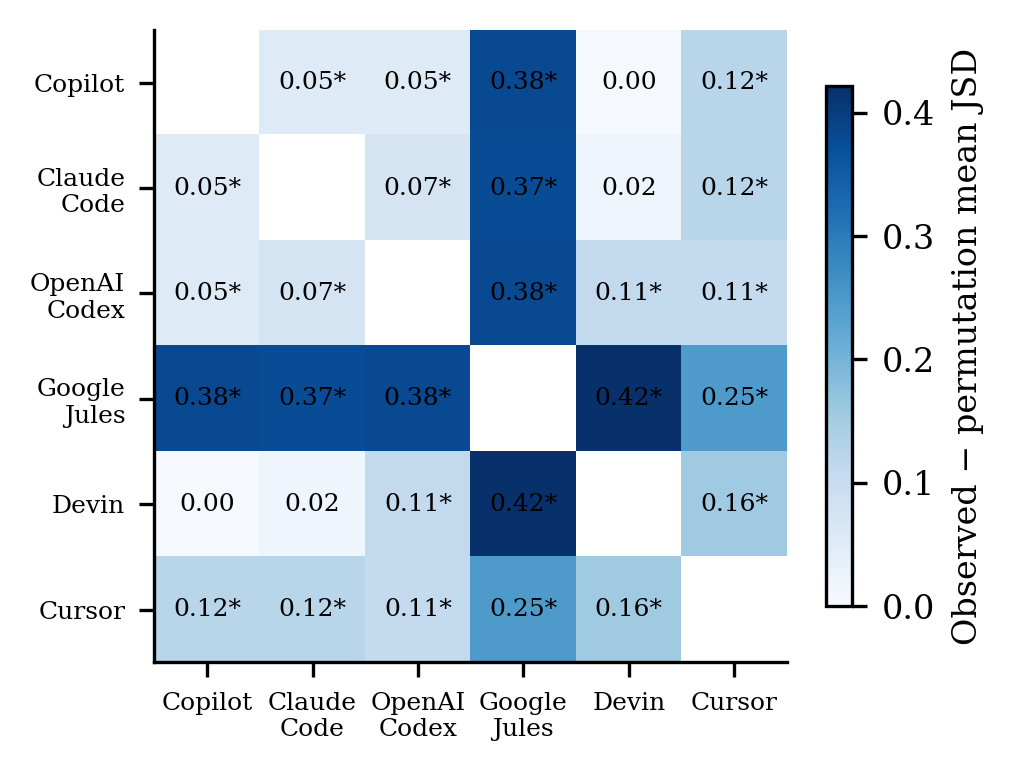}
    \caption{Within-repository Jensen--Shannon distance between agent category distributions, shown as the excess of the observed mean over the mean under within-repository label permutation. Asterisks mark pairs whose observed mean exceeds the permutation null (BH-adjusted $p<0.05$); pairwise repository counts vary.}
    \label{fig:jsd}
\end{figure}

\textbf{Within-repository comparison.} In the 3,393 repositories where at least two agents contributed authored emoji, we compare agents' category distributions by mean Jensen--Shannon distance (JSD). Because JSD is large by chance with few PRs per agent per repository (chance levels 0.29--0.42), we compare each observed mean with a permutation null (agent labels shuffled within each repository, 1,000 repetitions; Figure~\ref{fig:jsd}). Observed means exceed chance for 13 of 15 pairs (BH-adjusted $p < 0.05$), so these differences do not merely reflect which repositories each agent works in. The excess is largest for Jules pairs (0.25--0.42; Copilot--Jules 0.746 vs.\ null 0.366), smaller for Cursor pairs (0.11--0.16) and Codex--Devin (0.11), and smallest for Copilot--Claude Code, Copilot--Codex and Claude Code--Codex (0.05--0.07). Copilot--Devin (0.319 vs.\ 0.314) and Claude Code--Devin (0.353 vs.\ 0.333; adjusted $p = 0.057$) are do not differ significantly from chance. Estimates are imprecise for pairs with few shared repositories (Devin--Jules 5, Cursor--Jules 11, Cursor--Devin 19), and Jules pairs are inflated by the \emph{other} class (see Type), which the permutation test does not remove.

\textbf{Template effect on the same PRs.} Comparing $H$ across cohorts of different sizes mixes template and sample-size effects: from the strict cohort (3,149,420 PRs) to the authored cohort (645,499), density $H$ falls 80.6\%, but the sample falls 79.5\% and $\varepsilon^2$ barely moves (0.131 to 0.125). Table~\ref{tab:template-effect} therefore compares three views of the same 645,499 PRs: removing body and repository templates lowers the density effect from $\varepsilon^2 = 0.191$ (large) to 0.140, and removing title templates too lowers it to 0.125 (medium), so templates shrink the between-agent density effect by about a third. Cram\'er's $V$ for dominant category rises from 0.159 to 0.173 ($\chi^2$ from 81,508.9 to 96,972.3), but since Jules drives it, we do not read this as evidence about other agents. Jules has the highest density in every view, and the only rank swap is between Copilot and Cursor (1.65 vs. 1.93 with templates kept; 1.34 vs. 1.28 once removed), whose densities differ negligibly ($|\delta| = 0.032$).
\begin{table}[t]
\centering
\caption{Template effects on density, comparing three views of the same 645,499 PRs. Values show the Kruskal--Wallis $H$, $\varepsilon^2$ effect size, and median density by agent.}
\label{tab:template-effect}
\scriptsize
\setlength{\tabcolsep}{3pt}
\resizebox{\columnwidth}{!}{%
\begin{tabular}{lrrrrrrrr}
\toprule
\textbf{View} & \textbf{$H$} & \textbf{$\varepsilon^2$} & \textbf{Copilot} & \textbf{Claude Code} & \textbf{Codex} & \textbf{Jules} & \textbf{Devin} & \textbf{Cursor} \\
\midrule
Templates kept (\emph{T})& 123,073 & 0.191 & 1.65 & 3.09 & 2.04 & 4.55 & 0.55 & 1.93 \\
Body and repository templates removed (\emph{B})& 90,422  & 0.140 & 1.34 & 2.44 & 1.84 & 3.82 & 0.53 & 1.28 \\
Title templates also removed (\emph{A}, main)& 80,363  & 0.125 & 1.34 & 2.43 & 1.83 & 3.25 & 0.53 & 1.28 \\
\bottomrule
\end{tabular}%
}
\end{table}

\begin{figure}[ht]
    \centering
    \includegraphics[width=0.7\linewidth]{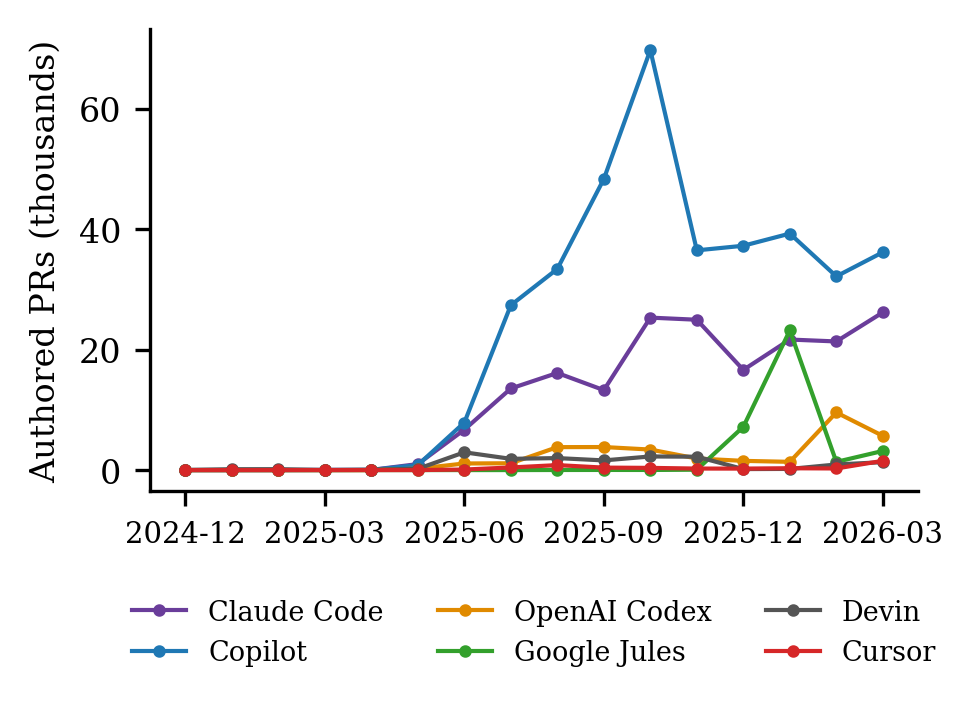}
    \caption{Monthly volume of authored-cohort PRs by agent, included as a temporal-coverage diagnostic rather than an estimated behavioral trend.}
    \label{fig:monthly}
\end{figure}
\textbf{Temporal coverage.} Activity is far from uniform (Figure~\ref{fig:monthly}). Jules contributes 86.7\% of its authored PRs in two months (December 2025: 7,194; January 2026: 23,199). Copilot begins in April 2025 and peaks at 69,753 in October 2025; Claude Code grows from May 2025; Devin peaks in June 2025 (2,955) and declines after November 2025; Cursor peaks at 1,541 in March 2026, up from a few hundred per month. Because agents were active in different periods, agent contrasts are partly contrasts between time windows, platform versions, user populations and repository types.

%% file: rq3.tex
\begin{tcolorbox}[summarybox]
\textit{\textbf{Templates account for a substantial part of the signal: on a class-capped sample, removing them lowers macro-F1 by 0.17 to 0.21 depending on protocol and model, yet performance stays well above chance (0.15 to 0.17) in every setting.}}
\end{tcolorbox}

\begin{table}[ht]
\centering
\caption{Macro-F1 by classifier, evaluation protocol and template treatment (mean $\pm$ s.d.\ over five seeds). The seed changes both the split and the model in the random and repository-disjoint protocols, but only the model in the two time-disjoint protocols, where the split is fixed; an s.d.\ of 0.000 for logistic regression there reflects a deterministic model on a fixed split, not a precise estimate. The dummy classifier is the chance reference.}
\label{tab:classifier-results}
\scriptsize
\setlength{\tabcolsep}{5pt}
\resizebox{\columnwidth}{!}{%
\begin{tabular}{llrrr}
\toprule
\textbf{Protocol} & \textbf{Features} & \textbf{Dummy} & \textbf{Logistic regression} & \textbf{Random forest} \\
\midrule
Random split & Templates kept    & 0.166 $\pm$ 0.001 & 0.759 $\pm$ 0.002 & 0.851 $\pm$ 0.003 \\
Random split & Templates removed & 0.166 $\pm$ 0.001 & 0.561 $\pm$ 0.002 & 0.667 $\pm$ 0.003 \\
\midrule
Repository-disjoint & Templates kept    & 0.167 $\pm$ 0.000 & 0.749 $\pm$ 0.014 & 0.799 $\pm$ 0.023 \\
Repository-disjoint & Templates removed & 0.167 $\pm$ 0.000 & 0.547 $\pm$ 0.009 & 0.618 $\pm$ 0.014 \\
\midrule
Time-disjoint & Templates kept    & 0.150 $\pm$ 0.002 & 0.541 $\pm$ 0.000 & 0.621 $\pm$ 0.001 \\
Time-disjoint & Templates removed & 0.150 $\pm$ 0.002 & 0.360 $\pm$ 0.000 & 0.451 $\pm$ 0.001 \\
Time-disjoint, per agent & Templates kept    & 0.167 $\pm$ 0.001 & 0.683 $\pm$ 0.000 & 0.722 $\pm$ 0.000 \\
Time-disjoint, per agent & Templates removed & 0.167 $\pm$ 0.001 & 0.474 $\pm$ 0.000 & 0.555 $\pm$ 0.001 \\
\bottomrule
\end{tabular}%
}
\end{table}

Table~\ref{tab:classifier-results} reports macro-F1 on a class-capped sample (154,242 PRs), averaged over all six classes. The lower scores under the global time cutoff may reflect temporal drift, but also the unequal per-agent coverage of a single global cutoff: Codex and Cursor skew late (45.5\% and 38.3\% of their PRs fall after the cutoff, against 25\% overall), whereas Jules, Devin and Copilot fall mostly before it (12.9\%, 13.9\% and 18.8\% after), leaving some agents with few training or test PRs. A per-agent split, training on each agent's earliest 75\%, lowers random-forest macro-F1 from 0.722 to 0.555 when templates are removed, a drop of 0.167 that is the same as under the global cutoff (0.170), so unequal coverage does not explain the template effect. The per-agent does raise absolute macro-F1 by about 0.10 (0.722 vs.\ 0.621 with templates, 0.555 vs.\ 0.451 without), so about half of the 0.22 to 0.23 gap between the random and global time-disjoint splits reflects coverage; the remaining 0.11 to 0.13 is consistent with temporal drift.

In the template-free, repository-disjoint setting, which tests generalization to unseen repositories without the template shortcut, the random forest reaches macro-F1 0.62 and accuracy 0.69 on 39{,}002 held-out PRs (single run, seed 42, as are the per-class F1 and importances below). Per-class F1 is highest for Jules (0.92) and Codex (0.72) and lowest for Cursor (0.20), the smallest class (1,068 test PRs vs.\ 8,353 for Jules). Impurity-based importances rank mean relative position (0.175), emoji density (0.145) and unique-emoji density (0.142) above every individual token frequency; the largest token-level ones are the warning sign (0.061), light bulb (0.058) and check mark (0.042), and title presence contributes little (0.013). Of the 32,039 authored light bulbs, 68.2\% come from Jules, 24.1\% from Copilot and 6.2\% from Claude Code, so the light bulb mainly separates Jules, consistent with Jules' label lines whose text varies and which whole-line template matching misses; the warning sign separates Codex and Devin, making up 18.7\% and 21.4\% of their authored tokens. Position and density thus appear to carry more identifying signal than individual symbols, although importances are descriptive, not causal, and impurity-based importances favor continuous features over sparse token counts.

%% file: discuss.tex
\noindent  \textbf{Prevalence and detector scope.}
For pooled prevalence, template handling matters far more than detector choice, but for some agents the detector matters too. Copilot and Claude Code account for 93\% of the flagged PRs, and almost none of theirs are false positives, so the legacy and strict detectors give nearly the same pooled share (42.1\% vs.\ 41.0\%). For Codex, Devin and Cursor, the two detectors are not interchangeable: a large share of their flagged PRs are ASCII or kaomoji matches only, and more than half of Codex's flagged PRs contain no strict emoji at all. The legacy detector also inflates the vocabulary from 1,714 to over 340,000 ``emoji'', so any vocabulary or diversity measure built on it describes the detector rather than the agents. Only 8.4\% of PRs keep an emoji once templates are removed, about one in five of those that contain one, so a prevalence figure says more about the footers of the highest-volume agents than about how agents write. Studies counting emoji in agent PRs should filter templates first and check detector false positives per agent.

\noindent \textbf{Template-aware measurement and fingerprinting.}
Template removal changes the size of effects more than their direction: density, position, and range still differ across agents, the density ranking changes only for two agents whose densities differ negligibly. The larger drop in $H$ across cohorts is mostly a sample-size effect, so comparisons of raw $H$ between cohorts of different sizes should be avoided. Title templates matter most for Jules, whose persona prefixes would otherwise dominate any title-based measure. Footers are the most visible fingerprint, yet without them agents still differ in their authored emoji, and classification on unseen repositories stays well above chance.

Three points follow for future work. First, style measures computed on raw agent PR text partly describe the tool, so template text should be separated from composed text before measuring, in titles as well as bodies, and both views reported wherever the choice could change a conclusion. Second, a random split overstates how well an agent can be recognized: with templates removed, random-forest macro-F1 falls from 0.667 on a random split to 0.618 on unseen repositories and 0.451 under a global time cutoff (0.555 when each agent is split on its own timeline), against chance (0.15 to 0.17; Table 6); the remaining signal is weaker and depends on when the PRs were written. Third, \citet{ghaleb2026fingerprinting} reach about 0.89 macro-F1 from 41 features under random five-fold cross-validation. The numbers are not comparable with ours (six agents, a class-capped sample, emoji features only, different splits and averaging), but the contrast suggests that emoji alone are a modest fingerprint. It also suggests that part of any fingerprint built from visible text may be signature, which a tool can change without altering the composed text. Random-split scores should therefore be read with the random-forest drop of 0.05 to 0.23 under repository- and time-disjoint evaluation in mind.

\noindent \textbf{Interpretation: style or signature?}
A check mark in a generated checklist most likely signals completion status rather than positive affect. It makes up 50--70\% of authored occurrences for five of six agents, and the \emph{face\_emotion} and \emph{heart\_love} categories stay below 0.5\% for every agent, so most authored emoji are plausibly structural; separating status markers from affective expressions needs human annotation, as in PRemo \cite{coutinho2025premo}. Persona prefixes such as Jules' (``Bolt:'', ``Palette:'' and ``Sentinel:'', which open about 48,000 of its PRs, 75.7\% of its strict-positive PRs) are repeated verbatim rather than composed per PR, which points to a fixed instruction or configuration; we did not verify the mechanism against Jules' documentation. Whether they count as style or signature depends on the question, so we report both views for density, the category association and agent identification; the other measures use the authored view only. The answer is therefore both, but unevenly. Most emoji-bearing PRs (79.5\%) carry only template emoji, yet authored emoji still differ across agents in density, position and range, and identify them well above chance on unseen repositories, though less well than with templates.

%% file: threats.tex
\textbf{Construct validity.}
The detector measures emoji presence, not intent, and the keyword-based category taxonomy is not validated against human labels; its \emph{other} class is particularly large for Jules (95.5\%). The strict detector passed 24 unit tests and an audit of legacy false positives. Two annotators independently labelled a stratified sample of 194 PRs (authored, template-only and unflagged, per agent; the second annotator labelled 188; sample and labels in the supplementary material). Agreement was 98.4\% (Cohen's $\kappa = 0.97$; three disagreements). Precision was 92\% for the authored view (95\% CI 82--97) and 95--97\% for the template filter (86--99), and none of the 68 unflagged PRs contained a missed emoji; the audit does not cover the taxonomy. Heuristic thresholds may leave lightly edited templates in the authored view, such as Jules’ emoji label lines whose text varies (see RQ3), and title-template detection may miss varied or infrequent prefixes while flagging widely used conventions such as gitmoji-style prefixes \cite{cuesta_gitmoji}. We therefore also report the view \emph{B}.

\textbf{Selection bias.}
The authored cohort includes only legacy-positive PRs with at least one authored emoji, so its medians do not represent all PRs or agent outputs. No strict tokens appeared in the 44{,}621 sampled legacy-negative PRs, but small numbers outside the legacy flag cannot be excluded, particularly for Copilot, Claude Code and Devin, whose legacy-negative samples are smallest (95\% upper bounds of 0.39\%–0.55\%). Copilot and Claude Code contribute 86\% of the authored cohort, so they dominate pooled results. AIDev agent labels may also be imperfect: a scan for other agents’ footers finds 2,451 Codex PRs with a Claude Code footer (4.9\% of Codex’s strict-positive PRs), but only 175 are in the authored cohort. Dropping the 227 cohort PRs with a Claude Code or Codex footer leaves all nine continuous effect sizes unchanged to four decimals (density $\varepsilon^2$ 0.1245 before and after), and dropping the 1{,}133 PRs with any other agent’s footer changes them by at most 0.0004; repository-disjoint random-forest macro-F1 moves from 0.804 to 0.806 with templates and from 0.622 to 0.624 without (seed 42). The Devin and Cursor patterns are broad (they match review-badge links), so the second exclusion is an upper bound, and a footer shows that another tool touched the PR, not that the label is wrong.

\textbf{Statistical limitations.}
PRs within repositories are not independent; repository-median and JSD analyses are sensitivity checks, not substitutes for clustered or mixed-effects inference. Agent cohorts also differ in repository coverage, and classification uses a class-capped sample, limiting comparisons with natural-distribution performance. Effect-size bands ($\varepsilon^2$, Cram\'er's $V$ with degrees-of-freedom-adjusted thresholds, and Cliff's $\delta$) are conventional guidelines. Full pairwise effect sizes, repository-cluster bootstrap intervals, within-repository permutation results and temporal sensitivity analyses are in the supplementary material.

\textbf{External validity.}
We study six agents with data up to 31 March 2026. Agents change quickly between versions, system prompts and footers, so the emoji profiles, template inventory and identification accuracy may not hold for later versions, other agents or repositories outside AIDev's selection criteria. Jules (concentrated in two months), Codex and Cursor each cover a narrow window, so the agent contrasts are partly contrasts between deployment periods.

%% file: conclusion.tex
Emoji in agent-authored PRs are mostly signature, but not only signature. In the AIDev corpus, 41\% of PRs contain an emoji, yet only 8.4\% keep one once body, repository and title templates are removed: 79.5\% of emoji-bearing PRs carry template emoji only. Among PRs with authored emoji, agents still differ in density, position and range, with seven of nine measures showing medium or large effects ($\varepsilon^2$ 0.06–0.24) and a medium category association (Cramér’s V = 0.173, driven almost entirely by Jules; $V \approx 0.04$ without it). Density and position effects are largely unchanged at repository level. On the same PRs, template removal shrinks the density effect from $\varepsilon^2 = 0.191$ to 0.125 and lowers agent-identification macro-F1 by 0.17 to 0.21 (0.799 to 0.618 on repository-disjoint evaluation), yet identification stays well above chance (0.15 to 0.17); title templates matter mainly for Jules. The results are not evidence of the agents' emotional states, nor do they identify agent-specific causal effects. Larger-scale annotation (including the category taxonomy), clustered or mixed-effects inference, time-matched comparisons, a sensitivity analysis of the template thresholds and detection of templates with varying text are needed before stronger claims.